\documentclass[conference]{IEEEtran}
\IEEEoverridecommandlockouts
\usepackage{cite}
\usepackage{amsmath,amssymb,amsfonts}
\usepackage{algorithmic}
\usepackage{graphicx}
\usepackage{textcomp}
\usepackage{xcolor}

\usepackage{booktabs} 
\usepackage{multirow} 
\usepackage[hidelinks]{hyperref} 
\usepackage{cleveref} 
\usepackage{amssymb}  

\def\BibTeX{{\rm B\kern-.05em{\sc i\kern-.025em b}\kern-.08em
    T\kern-.1667em\lower.7ex\hbox{E}\kern-.125emX}}
\begin{document}

\title{SplatStamp: Multi-View Visible Watermarking for Feed-Forward 3D Gaussian Splatting \\
\thanks{$^\dagger$ Corresponding author (chen1605@e.ntu.edu.sg).}
}

\author{\IEEEauthorblockN{Jiamin Yao}
\IEEEauthorblockA{
\textit{Jilin University} \\
Changchun, China \\
yaojiamin6x@gmail.com}
\and
\IEEEauthorblockN{Yang Chen$^\dagger$}
\IEEEauthorblockA{\textit{Nanyang Technological University} \\
Singapore \\
chen1605@e.ntu.edu.sg}
\and
\IEEEauthorblockN{Yi Yu}
\IEEEauthorblockA{
\textit{Jilin University}\\
Changchun, China \\
yuyi26@jlu.edu.cn}
\and
\IEEEauthorblockN{Yap-Peng Tan}
\IEEEauthorblockA{
\textit{VinUniversity}\\
Hanoi, Vietnam \\
yp.t@vinuni.edu.vn}
}

\maketitle

\begin{abstract}

Adding a source watermark as an image overlay is straightforward, but the overlay is not automatically carried over when the underlying 3D asset is shared and rendered outside original pipelines. This motivates incorporating the watermarking process into the 3D representation itself, yet keeping it legible across views while preserving the surrounding scene appearance remains challenging. When introduced through sparse reconstruction inputs, its visual form may become distorted or indistinct in novel views, while enhancing its visibility can introduce artifacts into the surrounding scene. We introduce SplatStamp, a test-time framework that embeds source watermarks as letter-based stamps in Gaussian representations produced by frozen feed-forward 3D Gaussian Splatting (3DGS) models. Our method optimizes bounded perturbations to sparse input images without updating the reconstruction model. We construct supervision targets by compositing the desired stamp onto original renderings and develop a region-aware marking objective to balance stamp reproduction and scene fidelity. Joint optimization across views encourages the stamp to remain recognizable while limiting changes to the surrounding scene. Experimental results on RealEstate10K and ACID datasets show readable stamps across various views and marking locations, with preserved appearance.

\end{abstract}


\section{Introduction}

3D Gaussian Splatting (3DGS)~\cite{kerbl20233d}, within a broader context of 3D representation learning~\cite{qian2022pointnext, chen2025ambiguity, qi2017pointnet++, chen2024adaptive, zhao2021point, wu2024point, chen2026pointvdp, wu2022point}, enables efficient novel view rendering through explicit Gaussian primitives. Subsequent advances improve this representation through structured organization~\cite{lu2024scaffold, chen2025dashgaussian, chen2026towards, ren2026fastgs, yu2024mip, liu2025learning}. Moving beyond per-scene reconstruction optimization, feed-forward methods directly predict these representations from sparse images~\cite{charatan2024pixelsplat, chen2024mvsplat, xu2025depthsplat, long2026idesplat, hong2024pf3plat, zhang2025flare, zhang2026sparsesplat, zhang2026anchorsplat, jeong2026viewsplat, chen2026gifsplat, liu2025monosplat}. These advances facilitate the creation and distribution of renderable 3D assets. Once a Gaussian asset is shared, however, other users can generate and redistribute images outside the creator's original rendering pipeline. Retaining visible source attribution in these outputs therefore becomes an important concern.

\begin{figure}[t]
  \centering
   \includegraphics[width=1.0\linewidth]{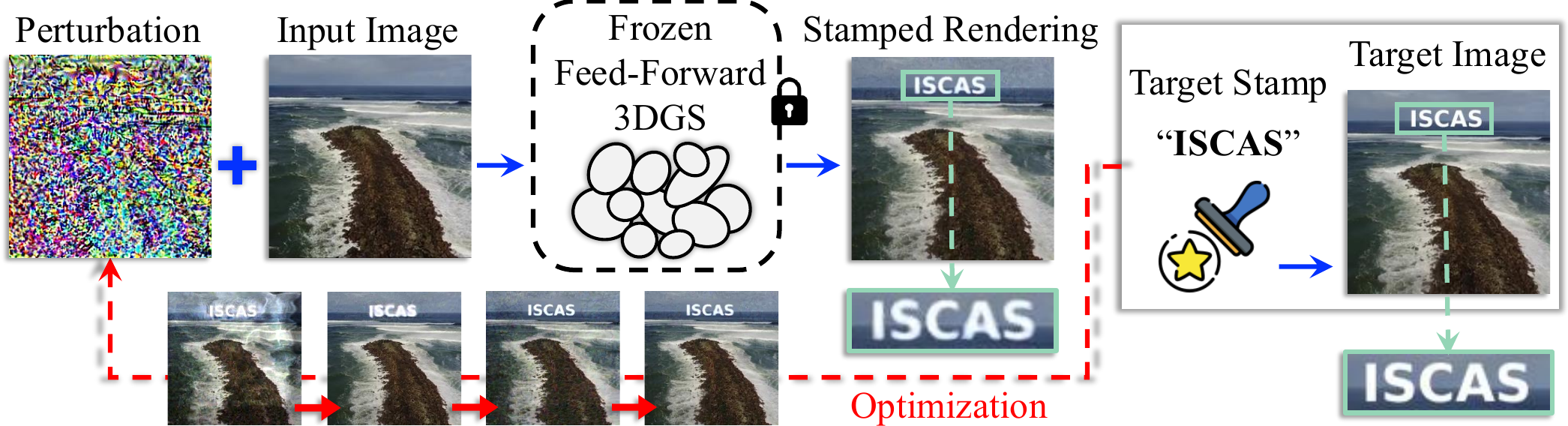}
   \caption{Overview of SplatStamp. Given sparse input images and a target stamp, our method optimizes constrained input perturbation at test time while keeping the feed-forward 3DGS model frozen. Blue arrows indicate the forward pass, while the red dashed arrow denotes backpropagation to update only the input perturbation. We balance stamp reproduction with fidelity to the original renderings outside the marked regions.}
   \label{fig:teaser}
\end{figure}

Image-space watermarking leaves the underlying Gaussian asset unchanged, where new images rendered from that asset can therefore omit the original overlay. Incorporating a visible watermark into the Gaussian representation allows the asset itself to carry attribution through standard rendering. Related 3DGS watermarking methods~\cite{zeng2026fading, li2026gaussianseal, jiang2025secure3dgs, chen2026seeing, hu2026se3dgsmark, li2026write}, including GuardSplat~\cite{chen2025guardsplat},
3D-GSW~\cite{jang20253d}, and GaussianMarker~\cite{huang2024gaussianmarker},
embed imperceptible messages for decoder-based
ownership verification. Advanced methods~\cite{li2025gsmarker, huang2025marksplatter, cheng2025x} further explore generalizable embedding through learned networks. We focus on letter-based visible watermarks that communicate source information, with the aim of retaining attribution and discouraging unattributed redistribution.

Inspired by these embedding principles, we pursue a different objective: optimizing input-driven perturbations to sparse images while keeping the feed-forward reconstruction model frozen and avoiding direct optimization of Gaussian parameters. This setting presents two coupled challenges. This setting presents two coupled challenges. First, \emph{cross-view readability}: changes in projection and occlusion can blur or distort letter strokes, making a watermark visible yet difficult to recognize. Second, \emph{background preservation}: input modifications can affect appearance beyond the intended watermark regions, particularly near letter boundaries. The objective is therefore to make the generated Gaussian representation display readable watermarks across a supported viewing range while preserving both global and local background fidelity.

To address these challenges, we introduce \textbf{SplatStamp} in Fig.~\ref{fig:teaser}, a test-time framework that optimizes bounded input perturbations while keeping the feed-forward 3DGS model and camera parameters fixed. We construct supervision targets by compositing the desired stamp onto original renderings and optimize through the differentiable reconstruction and rendering pipeline. Our region-aware objectives combine marked-region reconstruction, outside-region preservation, and additional local-background preservation. The local term emphasizes nearby discrepancies that can be underweighted when averaged over the entire background. Joint supervision across cameras encourages the shared Gaussian representation to reproduce readable stamps across views while preserving surrounding appearance. We evaluate SplatStamp on RealEstate10K~\cite{zhou2018stereo} and ACID~\cite{liu2021infinite} across different watermarks, marking locations, and views.

Our contributions are summarized as follows:

\begin{itemize}
    \item We formulate input-driven visible watermarking for feed-forward 3DGS, aiming to make Gaussian representations display readable
    letter-based stamps across views.

    \item We propose a test-time approach with region-aware objectives without updating the reconstruction model.

    \item We evaluate SplatStamp on diverse datasets, examining the stamp reproduction, cross-view readability, and background fidelity.
\end{itemize}

\section{Methodology}

\subsection{Preliminary}

For feed-forward 3DGS rendering, the posed context images $\mathcal{X}=\{(X_i,P_i)\}_{i=1}^{I}$ are inputs, where
$X_i\in[0,1]^{H\times W\times 3}$ and $P_i$ contains the camera intrinsics and extrinsics. A pretrained feed-forward model $\mathcal{E}_\theta$ predicts 3D Gaussian $\mathcal{G}$:
\begin{equation}
\mathcal{G}=\mathcal{E}_\theta(\mathcal{X})
=\{(\mu_j,\alpha_j,\Sigma_j,c_j)\}_{j=1}^{N},
\label{eq:3dgs_train}
\end{equation} where $\mu_j$, $\alpha_j$, $\Sigma_j$, and $c_j$ denote position, opacity, covariance, and color attributes. Parameters $\theta$ remain frozen at inference. The pixel-aligned setting generates $N$ Gaussians. For rendering cameras $\mathcal{P}=\{P_k\}_{k=1}^{K}$,
the original views are defined as:
\begin{equation}
Y_k=\mathcal{R}(\mathcal{G},P_k),\quad k=1,\ldots,K,
\label{eq:3dgs_encoder_decoder}
\end{equation}
with $\mathcal{Y}=\{Y_k\}_{k=1}^{K}$. $\mathcal{R}$ is the Gaussian rendering operator.

\subsection{SplatStamp}

\subsubsection{Stamp Target Construction}

Let $\boldsymbol{\ell}=(\ell_1,\ldots,\ell_L)$
denote a source watermark consisting of $L$ letters from an alphabet, such as \texttt{ISCAS}.
Rasterizing the watermark with a prescribed font and color
produces an RGB stamp
$T\in[0,1]^{h\times w\times 3}$
and an alpha mask
$A\in[0,1]^{h\times w}$.
The alpha mask specifies the letter foreground,
including partially transparent boundary pixels. For each supervision camera $P_k$, a layout operator $\mathcal{W}_{\xi_k}$ places the stamp on the image canvas:
$(T_k,A_k)=\mathcal{W}_{\xi_k}(T,A)$,
where $\xi_k$ specifies its image-space placement and scale,
$T_k\in[0,1]^{H\times W\times 3}$, and
$A_k\in[0,1]^{H\times W}$.
We use a fixed image-space layout across the supervised
views, with $\xi_k=\xi$ for all $k$. We define the marking region as the axis-aligned bounding
box of the letter foreground:
\begin{equation}
\begin{aligned}
\Omega_k
=
\operatorname{box}
\bigl(\{(u,v):A_k(u,v)>0\}\bigr),\\
M_k(u,v)
=
\mathbf{1}\bigl[(u,v)\in\Omega_k\bigr],
\end{aligned}
\label{eq:stamp_marking_mask}
\end{equation}
where $\mathbf{1}[\cdot]$ is the indicator function.
Thus, $M_k\in\{0,1\}^{H\times W}$ includes both
the letter strokes and the intervening background
within the bounding box.
In contrast, $A_k$ controls the actual letter foreground,
and satisfies $A_k\odot(1-M_k)=0$. To identify nearby background pixels, we construct
a local-background weighting mask within the expanded text bounding box:
\begin{equation}
\begin{aligned}
Q_k^{(m)}&=\operatorname{Expand}_m(M_k),\\
B_k&=Q_k^{(m)}\odot(1-A_k),
\end{aligned}
\label{eq:stamp_local_mask}
\end{equation}
where $\operatorname{Expand}_m$ expands each side of the tight bounding box by $m$ pixels and clips it to the image canvas.
The bounding-box expansion margin $m$ controls the extent of local-background supervision.
By construction, $Q_k^{(m)}\in\{0,1\}^{H\times W}$ and $B_k\in[0,1]^{H\times W}$.
The fixed layout yields identical $T_k$, $A_k$, $M_k$, $Q_k^{(m)}$, and $B_k$ across the supervised views. Using the original rendering $Y_k$ as the background,
we construct the composite target:
\begin{equation}
Y_k^{\mathrm{tar}}
=
(1-A_k)\odot Y_k
+
A_k\odot T_k,
\label{eq:stamp_target}
\end{equation}
where $\odot$ denotes element-wise multiplication
and spatial masks are broadcast across RGB channels. The target introduces the stamp while coinciding with the original rendering wherever $A_k=0$. All targets encode the watermark $\boldsymbol{\ell}$ and remain fixed during optimization, and the masks apply only to rendered-image supervision.

\subsubsection{Input-Driven Marked Rendering}

We optimize context-image perturbations
$\Delta=\{\delta_i\}_{i=1}^{I}$, where
$\delta_i\in\mathbb{R}^{H\times W\times 3}$.
The perturbations are constrained by:
\begin{equation}
\mathcal{S}_{\epsilon}
=
\left\{
\Delta:
\|\delta_i\|_{\infty}\leq\epsilon,\;
i=1,\ldots,I
\right\},
\label{eq:stamp_budget}
\end{equation}
where $\epsilon$ is the perturbation budget that controls the maximum input modification. The perturbations are optimized over the context images. We construct the modified context images as:
\begin{equation}
\begin{aligned}
X_i^{\mathrm{s}}
=
\operatorname{clip}(X_i+\delta_i,0,1),\\
\mathcal{X}^{\mathrm{s}}
=
\{(X_i^{\mathrm{s}},P_i)\}_{i=1}^{I}.
\end{aligned}
\label{eq:stamp_inputs}
\end{equation}
The frozen model then predicts
a marked Gaussian representation, which is rendered at the supervision cameras:
\begin{equation}
\begin{aligned}
\mathcal{G}^{\mathrm{s}}
&=
\mathcal{E}_{\theta}(\mathcal{X}^{\mathrm{s}}),\\
Y_k^{\mathrm{s}}
&=
\mathcal{R}(\mathcal{G}^{\mathrm{s}},P_k),
\end{aligned}
\label{eq:stamp_rendering}
\end{equation}
where gradients propagate through reconstruction and rendering to the input perturbations, while the reconstruction and camera parameters remain unchanged.

\begin{table*}[t]
\centering
\caption{Regional rendering quality on the RealEstate10K and ACID datasets. We report PSNR$\uparrow$, SSIM$\uparrow$, and LPIPS$\downarrow$ for the background regions to measure fidelity quality under various perturbation budgets.}
\label{tab:main}
\small
\setlength{\tabcolsep}{2.0pt}
\renewcommand{\arraystretch}{1.1}
\begin{tabular}{l|ccc|ccc|ccc|ccc|ccc|ccc}
\toprule
\multirow{4}{*}{Methods} & \multicolumn{9}{c|}{RealEstate10K} & \multicolumn{9}{c}{ACID} \\
\cmidrule(lr){2-19}
& \multicolumn{3}{c|}{8/255}
& \multicolumn{3}{c|}{16/255}
& \multicolumn{3}{c|}{24/255} 
& \multicolumn{3}{c|}{8/255}
& \multicolumn{3}{c|}{16/255}
& \multicolumn{3}{c}{24/255} \\
\cmidrule(lr){2-19}
& PSNR & SSIM & LPIPS
& PSNR & SSIM & LPIPS
& PSNR & SSIM & LPIPS
& PSNR & SSIM & LPIPS
& PSNR & SSIM & LPIPS
& PSNR & SSIM & LPIPS\\
\midrule
Original
&30.35 &0.922 &0.080 
&30.35 &0.922 &0.080 
&30.35 &0.922 &0.080
&28.44 &0.869 &0.102
&28.44 &0.869 &0.102
&28.44 &0.869 &0.102\\
\midrule
Stamped
&30.19 &0.913 &0.118 
&30.25 &0.915 &0.106 
&30.25 &0.916 &0.104
&27.86 &0.842 &0.194
&27.98 &0.843 &0.187
&28.04 &0.845 &0.180 \\
\bottomrule
\end{tabular}
\end{table*}

\begin{figure*}[t]
  \centering
   \includegraphics[width=1.0\linewidth]{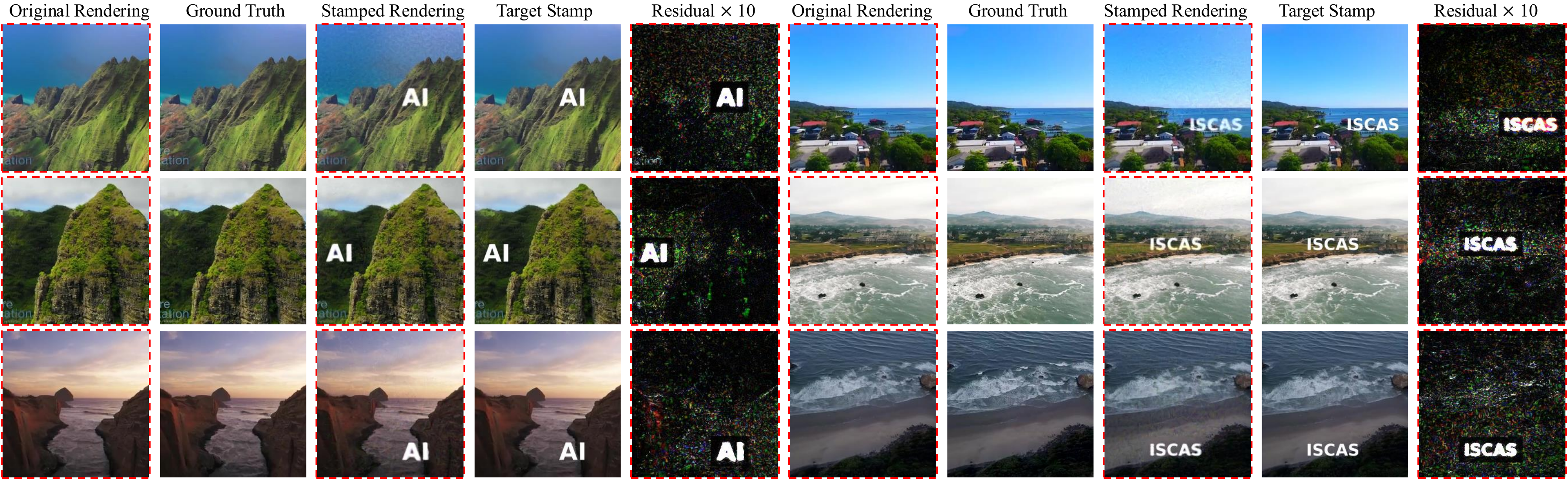}
   \caption{Qualitative results on ACID. Each group shows the original rendering, ground truth, stamped rendering, composite target, and 10 times amplified pixel-wise residual maps covering different scenes, stamps, and marking locations.}
   \label{fig:acid}
\end{figure*}

\begin{figure}[t]
  \centering
   \includegraphics[width=1.0\linewidth]{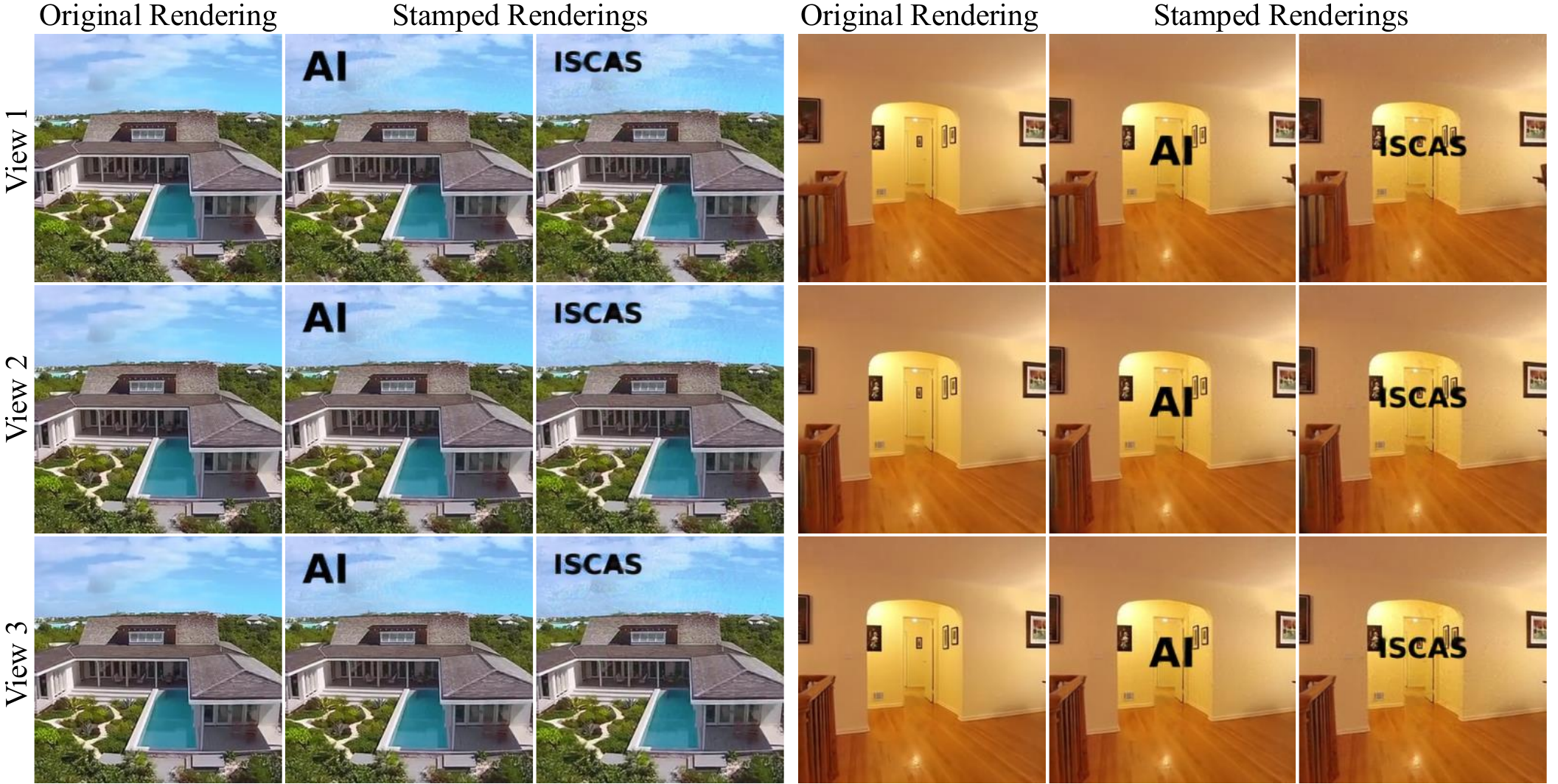}
   \caption{Qualitative results on RealEstate10K. For each scene, we compare original renderings with renderings stamped with \texttt{AI} and \texttt{ISCAS} from three views to evaluate cross-view consistency.}
   \label{fig:re10k}
\end{figure}

\subsubsection{Region-Aware Objective and Optimization}

We balance stamp reproduction and scene fidelity
using three region-normalized reconstruction terms.
The text loss encourages the stamped rendering to reproduce
the target letter appearance, weighted by the alpha mask $A_k$:
\begin{equation}
\mathcal{L}_{\mathrm{text}}
=
\frac{1}{K}\sum_{k=1}^{K}
\frac{
\left\|
A_k\odot
\left(Y_k^{\mathrm{s}}-Y_k^{\mathrm{tar}}\right)
\right\|_1
}{
3\left\|A_k\right\|_1
}.
\label{eq:stamp_loss_text}
\end{equation}
This term supervises visual stamp reproduction. To preserve the scene background, we use the complementary alpha mask $1-A_k$, which also covers background gaps within the text bounding box:
\begin{equation}
\mathcal{L}_{\mathrm{outside}}
=
\frac{1}{K}\sum_{k=1}^{K}
\frac{
\left\|
(1-A_k)\odot
\left(Y_k^{\mathrm{s}}-Y_k^{\mathrm{tar}}\right)
\right\|_1
}{
3\left\|1-A_k\right\|_1
}.
\label{eq:stamp_loss_outside}
\end{equation}
The target equals the original rendering wherever $A_k=0$, while partially transparent letter boundaries retain the composite target. Averaging over the entire background can underemphasize localized artifacts near the stamp. We therefore add a separately normalized local-background term:
\begin{equation}
\mathcal{L}_{\mathrm{nearby}}
=
\frac{1}{K}\sum_{k=1}^{K}
\frac{
\left\|
B_k\odot
\left(Y_k^{\mathrm{s}}-Y_k^{\mathrm{tar}}\right)
\right\|_1
}{
3\left\|B_k\right\|_1
}.
\label{eq:stamp_loss_nearby}
\end{equation}
The nearby term uses the same composite target and emphasizes local background within the expanded text bounding box, including gaps between letters.
It overlaps with $\mathcal{L}_{\mathrm{outside}}$ and provides additional local supervision to reduce artifacts around letter contours. Therefore, the overall marking objective is:
\begin{equation}
\mathcal{L}_{\mathrm{stamp}}
=
\mathcal{L}_{\mathrm{text}}
+
\lambda_1\mathcal{L}_{\mathrm{outside}}
+
\lambda_2\mathcal{L}_{\mathrm{nearby}},
\label{eq:stamp_loss_total}
\end{equation}
where $\lambda_1$ and $\lambda_2$ control global
and local background preservation. We approximately solve the constrained problem as:
\begin{equation}
\Delta^{\star}
\in
\underset{\Delta\in\mathcal{S}_{\epsilon}}
{\operatorname{arg\,min}}
\;
\mathcal{L}_{\mathrm{stamp}}(\Delta),
\label{eq:stamp_optimization}
\end{equation}
optimizing only the context-image perturbations under the input modification budget while keeping the reconstruction parameters $\theta$ and all camera parameters fixed.

\section{Experiments}

\subsection{Experimental Settings}

\subsubsection{Datasets, Evaluation Metrics, and Configurations} We evaluate on two large-scale datasets: RealEstate10K~\cite{zhou2018stereo} and ACID~\cite{liu2021infinite}, measuring PSNR, SSIM, and LPIPS. The experiments are conducted on a pretrained feed-forward 3DGS model, MVSplat~\cite{chen2024mvsplat}, remaining frozen in all settings.

\subsubsection{Implementation Details} 

The model receives two context views and renders three novel target views for each scene. We optimize the input perturbations for 2500 steps, setting $\lambda_1$ as $3$ and $\lambda_2$ as $1.5$. The margin $m$ is set to $8$, under perturbation budgets $\epsilon \in \{8/255, 16/255, 24/255\}$. All experiments are conducted on two NVIDIA GeForce RTX 4090 GPUs.

\begin{figure}[t]
  \centering
   \includegraphics[width=1.0\linewidth]{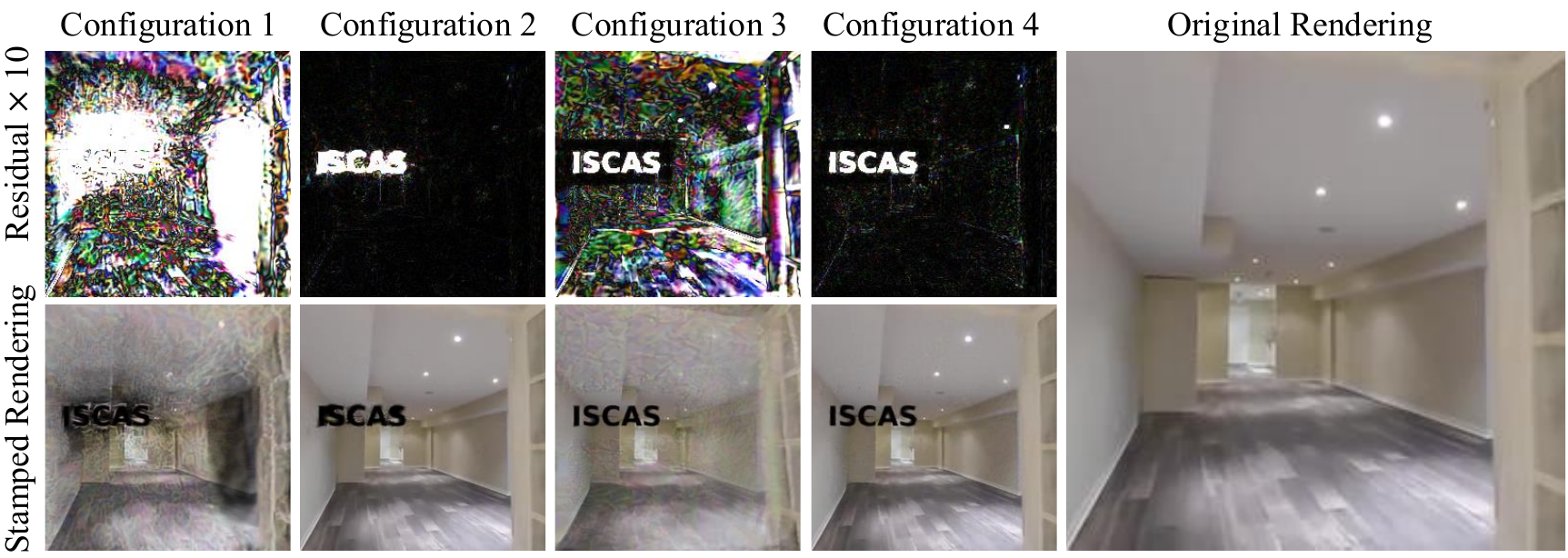}
   \caption{Ablation of loss components. The original rendering is provided on the right, and four configurations correspond to the text-only, text-plus-outside, text-plus-nearby, and full objectives, respectively. The top row shows amplified residuals, and the bottom row shows stamped renderings.}
   \label{fig:loss}
\end{figure}

\begin{table}[t]
\centering
\caption{
Ablation of loss-weight ratios in the background region.
}
\label{tab:ablation_loss_weights}
\small
\setlength{\tabcolsep}{5.5pt}
\renewcommand{\arraystretch}{1.1}
\begin{tabular}{c|c|c|c|c|c|c}
\toprule
($\lambda_1$, $\lambda_2$) & (2, 1.5) & (2, 2) & (2, 3) & (3, 1.5) & (3, 2) & (3, 3) \\
\midrule
PSNR$\uparrow$
&27.55 &27.61 &27.39 &27.88 &27.87 &27.75 \\
SSIM$\uparrow$
&0.825 &0.823 &0.815 &0.839 &0.838 &0.832 \\
LPIPS$\downarrow$
&0.215 &0.220 &0.232 &0.191 &0.194 &0.205 \\
\bottomrule
\end{tabular}
\end{table}

\begin{figure}[t]
  \centering
   \includegraphics[width=1.0\linewidth]{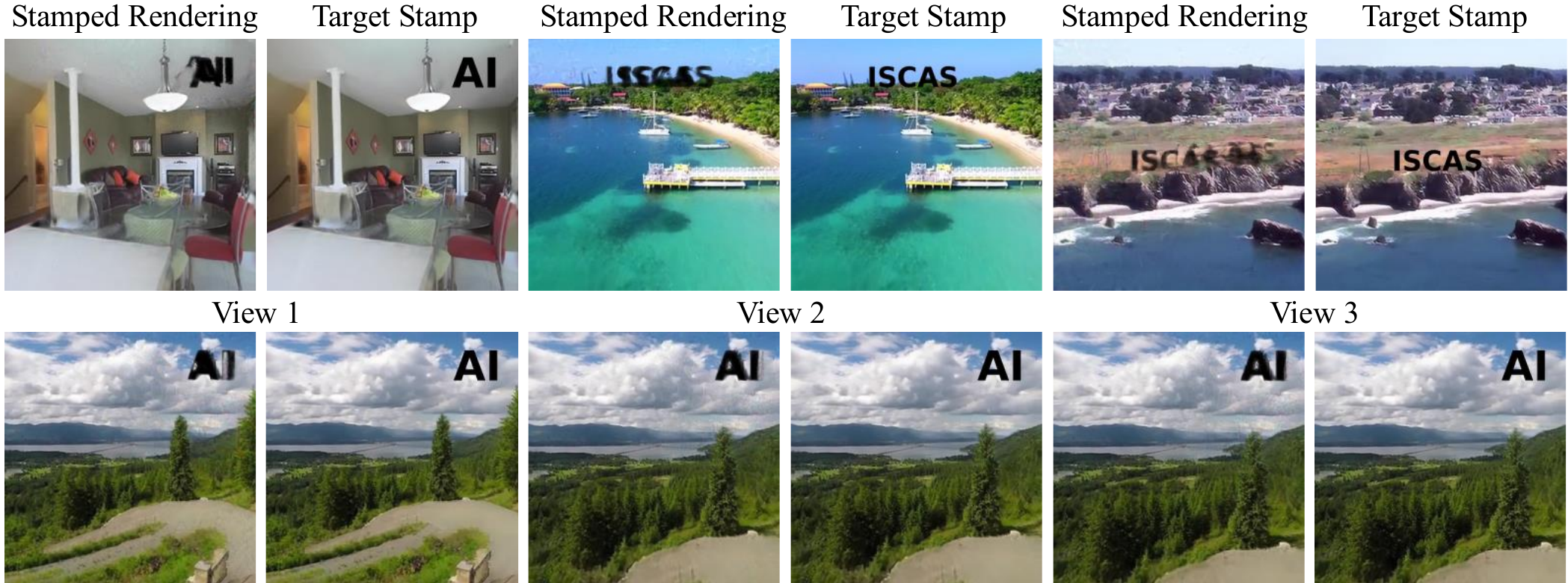}
   \caption{Corner cases with letter-based distortions in complex scenes.}
   \label{fig:case}
\end{figure}

\begin{table}[t]
\centering
\caption{
Ablation of expansion margin.
}
\label{tab:ablation_m}
\small
\setlength{\tabcolsep}{8.5pt}
\renewcommand{\arraystretch}{1.1}
\begin{tabular}{c|ccccc}
\toprule
$m$ & 0 & 4 & 8 & 12 & 16
 \\
\midrule
PSNR$\uparrow$
&27.70 &27.86 &27.88 &27.87 &27.86 \\
SSIM$\uparrow$
&0.828 &0.835 &0.839 &0.841 &0.844\\
LPIPS$\downarrow$
&0.208 &0.201 &0.191 &0.184 &0.173 \\
\bottomrule
\end{tabular}
\end{table}

\subsection{Main Results}

\subsubsection{Rendering Quality}

We evaluate the proposed method on RealEstate10K and ACID using MVSplat, reporting PSNR, SSIM, and LPIPS separately for the background region in~\Cref{tab:main}. Outside the marked region, the target coincides with the original rendering, allowing the corresponding metrics to quantify the preservation of the original scene appearance. Stamping introduces less background degradation on RealEstate10K than on ACID, with PSNR decreasing relative to the original renderings. Increasing the perturbation budget improves background quality on both datasets. Thus, within the evaluated range, larger input perturbation budgets do not necessarily increase background distortion.

\subsubsection{Qualitative Visualization}

We present qualitative results on RealEstate10K in Fig.~\ref{fig:re10k} and ACID in Fig.~\ref{fig:acid} using different letter-based watermarks and marking locations. Fig.~\ref{fig:acid} presents various scenes remaining clearly recognizable, while the surrounding scene appearance stays visually close to the original renderings. The amplified pixelwise residuals exhibit strong responses at the inserted letters and weaker differences across the background. These comparisons illustrate the reproduction of the intended watermarks while also revealing the background changes introduced by perturbations. Fig.~\ref{fig:re10k} examines the consistency of readable stamps across views. Meanwhile, the surrounding background appearance is largely preserved.

\subsection{Ablation Studies and Discussion}

To evaluate the effect of design choices, we conduct ablations on ACID dataset with a perturbation budget of $16/255$.

\subsubsection{Effect of Loss Components}

As shown in Fig.~\ref{fig:loss}, optimizing $\mathcal{L}_{\mathrm{text}}$ alone introduces substantial background distortion. Adding $\mathcal{L}_{\mathrm{outside}}$ markedly reduces
these changes, whereas adding only
$\mathcal{L}_{\mathrm{nearby}}$ leaves widespread artifacts outside the locally constrained region. Combining all terms provides both global background preservation and additional local emphasis, yielding the best visual balance between stamp clarity and background fidelity among the four configurations, with residuals concentrated in the marked region.

\subsubsection{Effect of Loss Weights}

We fix the weight of text loss to $1$ and evaluate six combinations of $\lambda_1$ as $2$ and $3$, and $\lambda_2$ as $1.5$, $2$, and $3$. As shown in~\Cref{tab:ablation_loss_weights}, increasing $\lambda_1$ from $2$ to $3$ improves background metrics. With this weight fixed at $3$, further increasing $\lambda_2$ reduces background quality. Among these settings, $3$ with $1.5$ achieves the best results across all three background metrics while producing legible stamps.

\subsubsection{Effect of Expansion Margin}

We evaluate the expansion margin $m$ in~\Cref{tab:ablation_m}. Small margins leave local texture artifacts around the stamp, whereas larger margins improve the visual continuity of the surrounding background. The value of $8$ achieves the highest PSNR. Since the evaluation box also expands with the expansion margin, these differences reflect changes in both rendering quality and the evaluated region. We adopt $8$ as a practical compromise between background fidelity and stamp appearance.

\subsubsection{Corner Cases}
SplatStamp may produce blurred letter boundaries and local artifacts when the scene is complex, or the stamp has limited contrast with its background in Fig.~\ref{fig:case}. These imperfections can reduce watermark readability. Improving stamp clarity and suppressing artifacts under such conditions remains a direction for future work.

\subsubsection{Future Work}
Future work will explore background-aware stamp placement
and color selection to improve contrast and avoid
highly textured regions. We also plan to investigate boundary-aware supervision for preserving letter strokes and adaptive weighting of local-background errors for suppressing nearby artifacts, while retaining the frozen reconstruction model.

\section{Conclusion}
We presented SplatStamp, a test-time framework for visible
source watermarking in frozen feed-forward 3DGS models. By optimizing input perturbations with region-aware objectives, SplatStamp incorporates letter-based stamps into Gaussian representations. Experiments on RealEstate10K and ACID demonstrate readable stamps while preserving backgrounds.

{
\bibliographystyle{IEEEtran}
\bibliography{IEEEabrv,ref}
 }



\end{document}